\pdfoutput=1
\documentclass[10pt,twocolumn,letterpaper]{article}
\usepackage[pagenumbers]{wacv}   %

\pdftrailerid{}

\definecolor{wacvblue}{rgb}{0.21,0.49,0.74}
\usepackage[pagebackref,breaklinks,colorlinks,allcolors=wacvblue]{hyperref}
\hypersetup{pdfauthor={Harsh C. Parikh},pdftitle={Cross-Split Near-Duplicates in MS COCO: A Compact Audit of Train-Val Leakage and What It Does to Detector mAP},pdfsubject={},pdfkeywords={},pdfcreator={},pdfproducer={}}

\graphicspath{{figures/}}
\newcommand{\tv}{$\leftrightarrow$}

\def\wacvPaperID{*****}
\def\confName{WACV}
\def\confYear{2027}

\title{Cross-Split Near-Duplicates in MS COCO:\\A Compact Audit of Train\tv Val Leakage and What It Does to Detector mAP}
\author{Harsh C. Parikh}

\begin{document}
\maketitle

\begin{abstract}
Near-duplicates shared between a benchmark's training and evaluation splits can inflate reported scores, but their effect on detection metrics within a benchmark has, to our knowledge, not been measured. We audit MS COCO 2017 train\tv val and estimate the effect. On the 194 affected images, no inflation of AP is detectable for four COCO-trained detectors: in a difference-in-differences design against an Objects365-trained control, every pre-specified 95\% interval includes zero, though these intervals remain compatible with effects of up to 6.3\,AP. Scaled by the affected images' share of val2017's non-crowd instances, this corresponds to roughly 0.25\,AP of val2017 mAP, a first-order magnitude estimate rather than a strict bound, since AP is not additive over images. Leakage is real but mostly same-session. With DINOv2 retrieval at an off-benchmark-calibrated threshold and an independent pHash / local-feature verification tier, 194 of 5,000 val images (3.88\% [3.38, 4.45]) have a verified train near-duplicate, mostly frames from the same shooting session rather than re-posted photographs. A blind spot-check finds 84\% [76, 90] of verified pairs to be leakage. No val file is byte-identical to a train file. We close with a five-point reporting checklist.
\end{abstract}

\section{Introduction}
\label{sec:intro}
A benchmark score measures generalisation only if the evaluation images are unseen. Near-duplicates across splits (re-encoded, cropped or re-edited copies, or burst frames of the same scene) break that assumption quietly. Barz and Denzler showed this for CIFAR~\cite{barz2020cifair}, and Ramos et al.\ recently audited several visual datasets, reporting soft train\tv val leakage for roughly 3\% of COCO val2017~\cite{ramos2025leakage}. Prevalence alone does not answer the question practitioners care about: \emph{does the leakage move the metric?} For detection, the closest measurement we know of concerns pre-training data rather than a benchmark's own splits: Sun et al.\ compared COCO detection AP before and after excluding validation images with near-duplicates in the JFT-300M pre-training corpus~\cite{sun2017revisiting}. Within a detection benchmark, where models must localise memorised objects and not just recognise them, the effect has, to our knowledge, not been measured.

\begin{figure*}[t]
  \centering
  \includegraphics[width=0.92\textwidth]{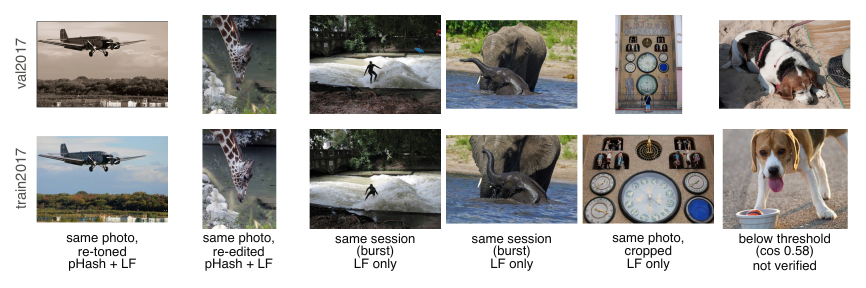}
  \caption{Example cross-split pairs (top: val2017, bottom: train2017) and the verification signal that passed. Most verified leakage is same-session bursts that pass local features only; the last pair falls just below the threshold and is not verified. Images: COCO (Flickr, CC BY-NC / BY-NC-ND / BY-NC-SA); per-image licences and sources in \cref{app:licences}.}
  \label{fig:examples}
\end{figure*}

\begin{table*}[t]
  \centering
  \caption{Cross-split prevalence: val2017 images with a verified train near-duplicate (top-10 retrieval). Wilson 95\% intervals.}
  \label{tab:prevalence}
  \small
  \begin{tabular}{lrrrrl}
\toprule
Tier / threshold & cosine $\tau$ & candidate pairs & verified pairs & flagged val & prevalence [Wilson 95\%] \\
\midrule
0.05\% FPR & 0.647 & 28,512 & 204 & 190 & 3.80\% [3.30, 4.37] \\
\textbf{0.1\% FPR (headline)} & 0.584 & 35,721 & 209 & 194 & 3.88\% [3.38, 4.45] \\
0.2\% FPR & 0.509 & 42,690 & 212 & 196 & 3.92\% [3.42, 4.49] \\
\midrule
Strict: pHash $\wedge$ LF agreement, 0.1\% & 0.584 & -- & 15 & 13 & 0.26\% [0.15, 0.44] \\
Exact: byte-identical file (MD5), cross-split & -- & -- & 0 & 0 & 0.00\% \\
\bottomrule
\end{tabular}

\end{table*}

\textbf{Contribution.} We give a controlled estimate, with intervals, of the effect of verified cross-split leakage on COCO detector AP. No effect is detectable on the 194 affected images, but the pre-specified intervals do not exclude effects of up to 6.3\,AP there; to first order, this corresponds to roughly 0.25\,AP of val2017 mAP. The design compares flagged images with instance-matched clean images across four COCO-trained detectors and nets out image difficulty with a detector never trained on COCO. Relative to a before/after-exclusion comparison, the design adds a difficulty control: removing images can change AP even without leakage if they are easier or harder than the rest, and the matched clean subset and the control are there to remove that difference. Supporting the effect estimate, we report a prevalence estimate consistent with Ramos et al.~\cite{ramos2025leakage}, with three additions: a threshold calibrated off-benchmark before any COCO pair was seen, a separate verification tier with a blind precision spot-check, and an exact-duplicate census.

\textbf{Why this matters for foundation models.} Vision and vision-language foundation models are trained on web-scale corpora~\cite{radford2021clip,schuhmann2022laion} and are still evaluated on COCO-derived benchmarks, so the same failure mode now arises between pre-training data and evaluation sets, at far larger scale. The pipeline here (calibrated retrieval, independent verification, a measured precision, and a controlled effect estimate) transfers directly to auditing such corpora, and COCO provides a setting small enough to measure it end to end.

\section{Method}
\label{sec:method}
\textbf{Overview.} The audit has two parts. First, we find val2017 images that have a near-duplicate in train2017: an image-embedding model proposes candidate pairs, a similarity threshold fixed on a different dataset selects them, and two independent image-matching tests verify them. Second, we ask whether detectors trained on train2017 score higher on the flagged images than image difficulty alone would explain.

\textbf{Candidate retrieval.} Each of the 118,287 train2017 and 5,000 val2017 images~\cite{lin2014coco} is represented by its DINOv2 ViT-B/14 embedding~\cite{oquab2024dinov2}, a self-supervised image representation in which visually similar images lie close together (pinned public weights, standard preprocessing, L2-normalised CLS token). For every val image we retrieve the 10 train images with the highest cosine similarity, by exact search. All downloads were checksum-verified; no image was missing or corrupt.

\textbf{Threshold fixed off-benchmark.} A similarity threshold chosen by inspecting COCO pairs would be tuned to the answer. Following the ciFAIR line~\cite{barz2020cifair}, we therefore fix it on CIFAR-100~\cite{krizhevsky2009cifar} before any COCO pair is examined. The threshold $\tau{=}0.584$ is the cosine similarity exceeded by 0.1\% of all 49,995,000 pairs of distinct test images, a 0.1\% false-positive rate (FPR); 0.05\% and 0.2\% thresholds are kept for sensitivity analysis. To check that $\tau$ still catches edited copies, we apply synthetic edits and measure how often the edited copy exceeds $\tau$ (the true-positive rate, TPR): 98.9\% for crop-resize, 99.8\% for JPEG re-encoding, 99.6\% for letterboxing, and $\geq$99.98\% for flips, colour jitter and aspect padding.

\textbf{Verification.} Embedding similarity also links different photographs of similar scenes, so $\tau$ only selects candidates (35,721 pairs); it does not decide what counts as a near-duplicate. A candidate pair is \emph{verified} if it also passes one of two independent image-matching tests, each run with and without mirroring one image. (i)~\emph{Perceptual hash} (pHash~\cite{zauner2010phash}): each image is reduced to a 64-bit fingerprint of its coarse structure, which survives re-encoding and resizing; a pair passes if at most 10 of the 64 bits differ (Hamming distance $\leq$10). (ii)~\emph{Local features} (LF): SIFT keypoints~\cite{lowe2004sift} are matched between the two images, and a pair passes if at least 30 matches agree with a single homography (a planar perspective transformation) estimated with RANSAC~\cite{fischler1981ransac}. LF also matches crops and other shots of the same static scene. The LF bound was fixed on val-only calibration before any cross-split pair was computed. The pre-stated rule (0.1\% false positives on random val pairs) gave 7. It was raised to 30, the largest bound with synthetic TPR $>$99.5\%, because random pairs never exercise same-scene, different-photo cases such as two photographs of the same locomotive. We report sensitivity to this choice in \cref{sec:results} and \cref{tab:trace}. An image counts as \emph{flagged} if it has at least one verified train match; prevalence is flagged images divided by 5,000, with Wilson intervals~\cite{wilson1927}. Separately, an MD5 census of all files looks for byte-identical copies.

\begin{table*}[t]
  \centering
  \caption{COCO AP on full val2017 and on the frozen subsets (194 flagged, 194 matched clean). $\Delta$ = AP(flagged) $-$ AP(clean); DiD = $\Delta$ of the detector minus $\Delta$ of the Objects365 control. Subset APs are point estimates; 95\% intervals (1,000 paired image-bootstrap resamples, percentile) are given for $\Delta$ and DiD only. The first row is the implementation-matched primary contrast: same code and architecture as the control, different training data.}
  \label{tab:detectors}
  \small
  \begin{tabular}{llrrrll}
\toprule
Detector & train data & full val & flagged & clean & $\Delta$ [95\% CI] & DiD vs control [95\% CI] \\
\midrule
Faster R-CNN (mmdet, matched) & COCO & 37.4 & 43.3 & 42.9 & +0.38 [$-$3.82, +4.85] & +2.23 [$-$1.61, +5.96] \\
\midrule
Faster R-CNN (tv) & COCO & 36.9 & 42.7 & 41.6 & +1.08 [$-$3.76, +5.50] & +2.93 [$-$1.61, +6.28] \\
RetinaNet & COCO & 36.1 & 42.4 & 43.7 & $-$1.32 [$-$6.32, +3.60] & +0.53 [$-$3.73, +4.16] \\
DETR-R50 & COCO & 41.9 & 48.2 & 49.2 & $-$1.02 [$-$5.97, +4.15] & +0.83 [$-$4.09, +5.74] \\
\midrule
Faster R-CNN, Objects365 & Objects365 V2 & 32.2 & 35.5 & 37.3 & $-$1.85 [$-$6.25, +3.20] & -- \\
\bottomrule
\end{tabular}

\end{table*}

\textbf{Spot-check.} The author labelled a contact sheet of 100 verified pairs, sampled uniformly at random, and 50 pairs just below $\tau$, as \emph{same photograph}, \emph{same scene or session}, or \emph{not leakage}, blind to all metadata. This measures precision (the share of verified pairs that are leakage), not recall (the share of all leaked images that are found).

\textbf{Detector arm: subsets.} Flagged images may differ from other val images in ways unrelated to leakage; in particular, they may simply be easier. We therefore compare them with matched clean images and subtract the gap shown by a control detector never trained on COCO. Subsets were frozen as image-ID lists before any detector ran. \emph{Flagged}: the 194 flagged images. \emph{Matched clean}: 194 val images with no verified match at any threshold down to retrieval rank 100, chosen to match the flagged non-crowd instance histogram (1,455 vs.\ 1,438 instances; total-variation distance 0.012; worst per-category gap 3).

\textbf{Detectors.} We evaluate four COCO-trained detectors with public weights, spanning two-stage, one-stage and transformer designs: torchvision Faster R-CNN~\cite{ren2015fasterrcnn}, which proposes object regions and then classifies them, and RetinaNet~\cite{lin2017focal}, which predicts boxes densely in a single pass (both with a ResNet-50 FPN backbone~\cite{lin2017fpn}); DETR-R50~\cite{carion2020detr}, a transformer that predicts a set of boxes directly; and MMDetection~\cite{chen2019mmdetection} Faster R-CNN R50-FPN 1x. The \emph{control} is the same MMDetection architecture trained only on Objects365~V2~\cite{shao2019objects365} (ImageNet backbone, no COCO stage), with all 80 COCO categories mapped (69 by exact name). Because it was never trained on COCO, its flagged-vs-clean gap is taken to reflect image difficulty rather than leakage. The MMDetection COCO model, ported with the same converter as the control, reproduces its documented 37.4\,AP, which validates the port. All COCO-trained models reproduce their documented full-val AP to within 0.28.

\textbf{Estimands.} We use COCO AP@[.5:.95]: average precision computed per category over the detections pooled from all evaluated images, then averaged over intersection-over-union thresholds from 0.50 to 0.95 and over the categories present (all 80 on full val2017). The estimands, stated before inference, are the flagged-image advantage $\Delta_d = \mathrm{AP}_d(\text{flagged}) - \mathrm{AP}_d(\text{clean})$ of detector $d$ and the difference-in-differences $\mathrm{DiD}_d = \Delta_d - \Delta_\text{control}$, which removes the part of the advantage that the control shows as well. DiD isolates leakage if the control's gap reflects the same difficulty difference that the COCO-trained detectors face; we examine this assumption in \cref{sec:results}. Their 95\% intervals are percentile intervals from 1,000 image-bootstrap resamples~\cite{efron1993bootstrap}, shared across detectors. The pre-stated reading is an upper limit: when an interval includes zero, its upper end is reported.

\section{Results}
\label{sec:results}
\textbf{Prevalence.} At the headline threshold, 209 pairs verify, flagging 194 val images: 3.88\% [3.38, 4.45] (\cref{tab:prevalence}). This is consistent with the roughly 3\% reported by Ramos et al.~\cite{ramos2025leakage}. The embedding threshold barely matters once verification is applied (3.80--3.92\%). Of the 194 flagged images, 13 have a match that passes both pHash and local-feature verification, 179 pass local features only (predominantly burst or same-session shots), and 2 pass pHash only. The 2 pHash-only matches have no local-feature inliers; we keep them under the pre-stated rule, and in the spot-check one of them was the same scene. No val2017 file is byte-identical (MD5) to any train2017 file. Retrieval and pHash would catch such copies: all 16 byte-identical pairs within train2017 have pHash distance 0 and cosine 1.000.

\textbf{Precision and sensitivity.} A manual spot-check of 100 randomly sampled verified pairs, labelled blind to all metadata, found 84\% [76, 90] to be cross-split leakage: 35\% [26, 45] the same photograph, the rest the same scene or session. None of 50 pairs just below the threshold was leakage (\cref{tab:spotcheck} also splits verified pairs by upload gap and mechanism). Recall on real pairs is not measured. The synthetic TPRs and the absence of leakage just below $\tau$ suggest few misses near the threshold, but the synthetic edits do not model same-session shots, and limited retrieval depth misses some matches: on a seeded 300-image sample, checking ranks 11--100 adds 1.0 point [0.3, 2.9], so the count is a lower bound with respect to retrieval depth. The count also depends on the LF bound: 9.32\%, 5.38\% and 2.84\% at bounds 7, 15 and 50 (\cref{tab:trace}). Flickr photo IDs, which follow upload order, give exploratory, post-hoc corroboration: 78\% of verified pairs lie within $10^6$ IDs, against 0\% of below-threshold pairs (\cref{tab:flickr}). The signal is one-sided (a small gap indicates a shared upload, a large gap is inconclusive), so it complements, and does not replace, the spot-check.

\textbf{Effect on the flagged images.} No inflation is detectable: every $\Delta$ and DiD interval includes zero (\cref{tab:detectors}). The intervals remain compatible with effects of several AP, however. The largest upper limit among the pre-stated DiD intervals is 6.28\,AP (torchvision Faster R-CNN, all 80 categories); with the alternative interval methods and the 69 exact-name categories of \cref{tab:robust}, upper limits reach 8.28\,AP. The implementation-matched primary contrast gives DiD +2.23\,AP [$-$1.61, +5.96]. All four DiD point estimates are positive (+0.5 to +2.9), so a small effect is not excluded. The design has limited power: with 194 + 194 images the DiD standard error is about 2\,AP (2.5 for DETR), so effects below about 5--6\,AP (about 7\,AP for DETR) could not be detected reliably. Recomputing every interval with bias-corrected and basic methods, on all 80 and on the 69 exact-name categories, leaves one of 54 excluding zero (\cref{tab:robust}). That is fewer than the $\approx$2.7 expected by chance for independent intervals, so we do not treat it as a detection.

\textbf{What this means for val2017 mAP.} To express the result at the scale of the benchmark, we multiply the largest pre-stated DiD upper limit (6.28\,AP) by the flagged images' share of val2017's non-crowd instances (1,438 / 36,335 = 3.96\%), which gives $\approx$0.25\,AP. This is a first-order magnitude estimate, not a strict bound on how much leakage inflates val2017 mAP. It treats val2017 AP as an instance-weighted average of AP on its parts, but COCO AP ranks detections pooled across all images, so it is not additive over images. About 16\% of flagged images are probably not leaked. On truly leaked images the upper limit scales to $\approx$7.5\,AP (6.28 / 0.84), while the val2017-level estimate ($\approx$0.25\,AP) is unchanged to first order: the leaked share shrinks and the upper limit grows by the same factor.

\textbf{Is the control adequate?} The DiD assumes that the control's flagged-vs-clean gap reflects the difficulty difference that the COCO-trained detectors face. Matching the architecture (the MMDetection pair) and the category histogram supports this, but different training data can change how detectors respond to the same images, and image overlap between Objects365 and COCO, both drawn from Flickr, is unmeasured. Two observations limit the concern without removing it. First, overlap that helped the control specifically on flagged images would raise its flagged-vs-clean gap and pull every DiD toward zero. The observed gap is negative, $-$1.85\,AP [$-$6.25, +3.20], so the data give no indication of such an advantage, but they cannot exclude it. Second, the control is not what makes the result null: subtracting its gap raises every upper limit, and without it the largest would be 5.50\,AP (the torchvision Faster R-CNN $\Delta$) rather than 6.28.

\section{Implications: a reporting checklist}
\label{sec:checklist}
\noindent(1)~Fix the near-duplicate threshold off-benchmark, before inspecting benchmark pairs, and report its FPR and TPR.
(2)~Verify candidates with an independent signal (pHash, local features), report each tier separately, and add an exact-hash census.
(3)~Spot-check a random sample of verified pairs blind to metadata and report precision with intervals.
(4)~Estimate the effect against matched clean images and a control model not trained on the benchmark, and report bounds, not only point estimates.
(5)~Release the flagged image IDs so that others can report scores with leaked images excluded.

\section{Limitations}
\label{sec:limits}
We audit a single benchmark with a single encoder. The pipeline is not specific to COCO, and applying it to other benchmarks and to pre-training corpora is the natural extension. A copy-detection descriptor~\cite{pizzi2022sscd} may find a different set. Prevalence is sensitive to the LF bound and is a lower bound with respect to retrieval depth, and the spot-check measures precision, not recall. The detector arm covers four detectors plus a control and has limited power: with DiD standard errors of about 2--2.5\,AP, effects below about 5--7\,AP on the flagged images could go undetected, and the val2017-level figure is a first-order estimate, not a bound. The DiD relies on the control capturing the difficulty difference between the subsets, and possible image overlap between Objects365 and COCO, both Flickr-sourced, is unmeasured. Same-photograph and same-session leakage may affect generalisation differently, but the sample does not support separate effect estimates: the closest proxy, the 13 images that pass both pHash and local-feature tests, is too small, and spot-check labels exist only for the 100 random verified pairs. Inference ran on Apple MPS rather than the reference GPUs, with full-val AP within 0.28 of documented values. The Flickr-ID analysis was post hoc and changes no reported number. Code, frozen subset lists, raw detections and all artefacts behind the printed numbers will be released publicly.

{
  \small
  \bibliographystyle{ieeenat_fullname}
  \bibliography{main}
}

\clearpage
\appendix
\section{Additional tables and figures}
\label{app:tables}

\begin{table*}[t]
  \centering
  \caption{Spot-check of the 100 randomly sampled verified pairs and 50 below-threshold pairs, labelled blind to metadata. Wilson 95\% intervals. Rows below the first split the same 100 pairs by Flickr-ID gap (post hoc) and by verification mechanism.}
  \label{tab:spotcheck}
  \small
  \begin{tabular}{lrrrrll}
\toprule
Pairs & $n$ & same photo & same scene & not leakage & leakage precision & same-photo precision \\
\midrule
\textbf{All verified (random sample)} & 100 & 35 & 49 & 16 & 84\% [76, 90] & 35\% [26, 45] \\
\quad Flickr-ID gap $\leq 10^6$ & 77 & 33 & 36 & 8 & 90\% [81, 95] & 43\% [32, 54] \\
\quad Flickr-ID gap $> 10^6$ & 23 & 2 & 13 & 8 & 65\% [45, 81] & 9\% [2, 27] \\
\quad pHash $\wedge$ LF (strict tier) & 7 & 5 & 2 & 0 & 7/7 & 5/7 \\
\quad LF only & 92 & 30 & 46 & 16 & 83\% [74, 89] & 33\% [24, 43] \\
\quad pHash only & 1 & 0 & 1 & 0 & 1/1 & 0/1 \\
\midrule
Below threshold (not verified) & 50 & 0 & 0 & 50 & 0\% [0, 7] & -- \\
\bottomrule
\end{tabular}

\end{table*}

\begin{table*}[t]
  \centering
  \caption{Source trace for the two prevalence sensitivity checks quoted in \cref{sec:results}. (a)~LF-bound sensitivity at the headline threshold; prevalence is flagged images divided by 5,000. (b)~Retrieval-depth check at the headline threshold; percent of the 300-image sample, Wilson 95\% interval. Generated directly from the saved pipeline outputs.}
  \label{tab:trace}
  \small
  \begin{tabular}{lrrr}
\toprule
\multicolumn{4}{l}{\emph{(a) LF-bound sensitivity} at $\tau{=}0.584$, top-10 retrieval, all 5,000 val images} \\
LF bound (inliers) & verified pairs & flagged val & prevalence (\%) \\
\midrule
7 & 694 & 466 & 9.32 \\
15 & 346 & 269 & 5.38 \\
\textbf{30 (headline)} & \textbf{209} & \textbf{194} & \textbf{3.88} \\
50 & 154 & 142 & 2.84 \\
\midrule
\multicolumn{4}{l}{\emph{(b) Retrieval depth}: seeded sample of 300 val images, 17,475 rank 11--100 pairs checked} \\
\multicolumn{3}{l}{flagged using ranks 1--10 / ranks 1--100} & 7 / 10 \\
\multicolumn{3}{l}{newly flagged (verified matches at ranks 12, 29, 47)} & 3 \\
\multicolumn{3}{l}{added share of the sample, Wilson 95\%} & 1.0 [0.34, 2.90] \\
\bottomrule
\end{tabular}

\end{table*}

\begin{table}[h]
  \centering
  \caption{Post-hoc Flickr-ID corroboration (exploratory; changes no reported number). Flickr photo IDs follow upload order, so nearby IDs indicate a shared upload. The $\leq 10^6$ cut is descriptive, not a classifier. 152 of the 194 flagged images have at least one such pair. Because the signal is one-sided, the 10\% of high-similarity \emph{unverified} candidates that share an upload batch suggests the verified count is more likely an under- than an overcount.}
  \label{tab:flickr}
  \resizebox{\columnwidth}{!}{\begin{tabular}{lrrr}
\toprule
Pair group & $n$ & median Flickr-ID gap & share with gap $\leq 10^6$ \\
\midrule
Verified pairs (headline) & 209 & 33,548 & 78.0\% \\
\quad incl.\ pHash & 17 & 2,096 & 76.5\% \\
\quad LF only & 192 & 154,027 & 78.1\% \\
Below threshold (contact sheet) & 50 & $2.5\times10^{9}$ & 0.0\% \\
Unverified, rank-1 cosine $\geq$ 0.9 & 263 & $1.1\times10^{9}$ & 10.3\% \\
\bottomrule
\end{tabular}
}
\end{table}

\begin{table*}[t]
  \centering
  \caption{Interval-method robustness. All $\Delta$ and DiD intervals (AP) are recomputed from the same 1,000 resamples with bias-corrected (BC) and basic intervals, on all 80 categories and on the 69 categories whose Objects365 label matches the COCO name exactly. One interval excludes zero ($^\dagger$): the torchvision Faster R-CNN DiD on the 69 exact categories, with the basic method ([+0.33, +8.28]; percentile [$-$0.94, +7.01], BC [$-$0.10, +8.02]). This is consistent with a possible small effect in the Faster R-CNN family; the matched MMDetection pair points the same way (+3.24\,AP, percentile [$-$0.88, +6.94]). It is 1 of 54 intervals in the table. About 2.7 would be expected to exclude zero at the 5\% level if the intervals were independent, and they are strongly correlated (shared resamples and control), so we do not treat it as a detection.}
  \label{tab:robust}
  \small
  \begin{tabular}{lllrlll}
\toprule
Detector & quantity & categories & estimate & percentile (pre-stated) & BC & basic \\
\midrule
Faster R-CNN (mmdet, matched) & $\Delta$ & 80 & +0.38 & [$-$3.82, +4.85] & [$-$4.14, +4.71] & [$-$4.08, +4.58] \\
Faster R-CNN (mmdet, matched) & $\Delta$ & 69 exact & $-$0.69 & [$-$5.53, +4.43] & [$-$5.49, +4.45] & [$-$5.81, +4.15] \\
Faster R-CNN (mmdet, matched) & DiD & 80 & +2.23 & [$-$1.61, +5.96] & [$-$1.50, +6.03] & [$-$1.50, +6.07] \\
Faster R-CNN (mmdet, matched) & DiD & 69 exact & +3.24 & [$-$0.88, +6.94] & [$-$0.68, +7.45] & [$-$0.47, +7.35] \\
\midrule
Faster R-CNN (tv) & $\Delta$ & 80 & +1.08 & [$-$3.76, +5.50] & [$-$3.23, +5.88] & [$-$3.34, +5.92] \\
Faster R-CNN (tv) & $\Delta$ & 69 exact & $-$0.26 & [$-$5.60, +4.48] & [$-$4.99, +4.91] & [$-$5.00, +5.08] \\
Faster R-CNN (tv) & DiD & 80 & +2.93 & [$-$1.61, +6.28] & [$-$0.90, +6.82] & [$-$0.42, +7.48] \\
Faster R-CNN (tv) & DiD & 69 exact & +3.67 & [$-$0.94, +7.01] & [$-$0.10, +8.02] & [+0.33, +8.28]$^\dagger$ \\
\midrule
RetinaNet & $\Delta$ & 80 & $-$1.32 & [$-$6.32, +3.60] & [$-$6.10, +3.93] & [$-$6.23, +3.69] \\
RetinaNet & $\Delta$ & 69 exact & $-$3.22 & [$-$8.64, +1.75] & [$-$8.34, +2.33] & [$-$8.19, +2.21] \\
RetinaNet & DiD & 80 & +0.53 & [$-$3.73, +4.16] & [$-$3.49, +4.26] & [$-$3.09, +4.80] \\
RetinaNet & DiD & 69 exact & +0.71 & [$-$3.76, +4.30] & [$-$3.30, +4.80] & [$-$2.88, +5.18] \\
\midrule
DETR-R50 & $\Delta$ & 80 & $-$1.02 & [$-$5.97, +4.15] & [$-$5.97, +4.18] & [$-$6.19, +3.94] \\
DETR-R50 & $\Delta$ & 69 exact & $-$2.67 & [$-$7.87, +2.87] & [$-$8.52, +2.40] & [$-$8.22, +2.53] \\
DETR-R50 & DiD & 80 & +0.83 & [$-$4.09, +5.74] & [$-$3.92, +5.97] & [$-$4.08, +5.76] \\
DETR-R50 & DiD & 69 exact & +1.25 & [$-$3.82, +6.32] & [$-$3.87, +6.31] & [$-$3.82, +6.33] \\
\midrule
Faster R-CNN, Objects365 & $\Delta$ & 80 & $-$1.85 & [$-$6.25, +3.20] & [$-$6.28, +3.18] & [$-$6.90, +2.55] \\
Faster R-CNN, Objects365 & $\Delta$ & 69 exact & $-$3.93 & [$-$8.58, +1.80] & [$-$9.07, +1.51] & [$-$9.65, +0.72] \\
\bottomrule
\end{tabular}

\end{table*}

\begin{table*}[t]
  \centering
  \caption{AP50, and AP on the 69 exact-name categories. 95\% percentile intervals.}
  \label{tab:detapp}
  \small
  \begin{tabular}{lllll}
\toprule
Detector & $\Delta$ AP50 & DiD AP50 & $\Delta$ AP (69 exact cats) & DiD AP (69 exact cats) \\
\midrule
Faster R-CNN (mmdet, matched) & $-$0.09 [$-$5.06, +5.61] & +1.85 [$-$2.94, +6.15] & $-$0.69 [$-$5.53, +4.43] & +3.24 [$-$0.88, +6.94] \\
Faster R-CNN (tv) & +1.58 [$-$3.61, +6.39] & +3.52 [$-$1.91, +7.13] & $-$0.26 [$-$5.60, +4.48] & +3.67 [$-$0.94, +7.01] \\
RetinaNet & $-$1.13 [$-$6.14, +4.68] & +0.80 [$-$4.60, +5.56] & $-$3.22 [$-$8.64, +1.75] & +0.71 [$-$3.76, +4.30] \\
DETR-R50 & $-$0.70 [$-$5.43, +4.37] & +1.24 [$-$4.56, +5.98] & $-$2.67 [$-$7.87, +2.87] & +1.25 [$-$3.82, +6.32] \\
Faster R-CNN, Objects365 & $-$1.94 [$-$6.93, +4.64] & -- & $-$3.93 [$-$8.58, +1.80] & -- \\
\bottomrule
\end{tabular}

\end{table*}

\noindent\textbf{Bootstrap bias.} Image-bootstrap resampling biases per-subset AP upward by about 2\,AP (+1.8 to +2.4 across detectors and subsets): resampled sets drop rare categories, and AP is nonlinear in duplicated images. Percentile intervals for per-subset AP are therefore not reported. $\Delta$ and DiD are essentially unaffected, because the bias is shared by both subsets (bootstrap-mean shift $\leq$0.33\,AP on all 80 categories; $\leq$0.50\,AP on the 69-category subset). Bias-corrected (BC) intervals are given for reference in \cref{tab:robust}.

\begin{figure*}[t]
  \centering
  \includegraphics[width=0.85\textwidth]{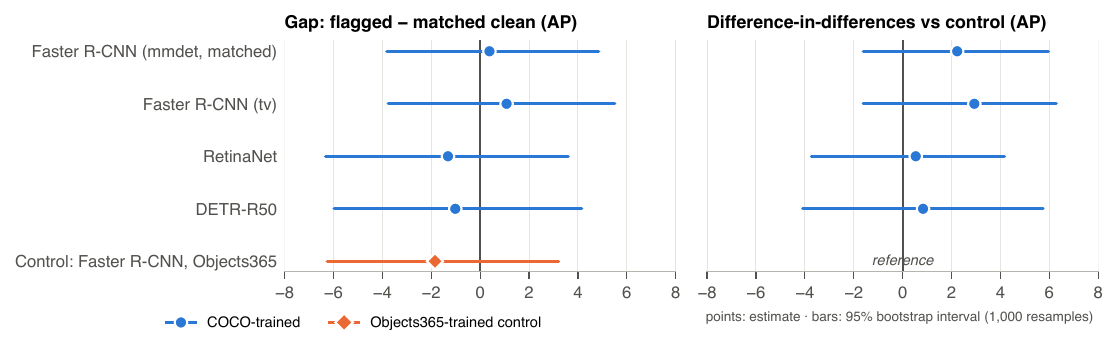}
  \caption{$\Delta$ (flagged $-$ clean) and DiD vs.\ the Objects365 control, with 95\% percentile intervals.}
  \label{fig:forest}
\end{figure*}

\begin{figure}[h]
  \centering
  \includegraphics[width=\columnwidth]{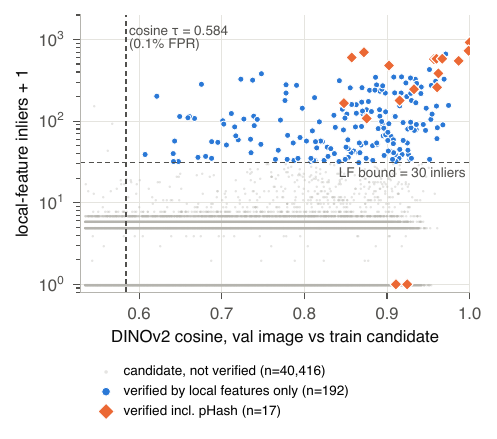}
  \caption{All 40,625 candidate pairs above the candidate screening bound (cosine 0.534, i.e.\ $\tau - 0.05$; the 0.2\% FPR row of \cref{tab:prevalence} adds the band down to 0.509): DINOv2 cosine vs.\ local-feature inliers. Verified pairs (209) are marked by mechanism.}
  \label{fig:plane}
\end{figure}

\begin{figure}[h]
  \centering
  \includegraphics[width=\columnwidth]{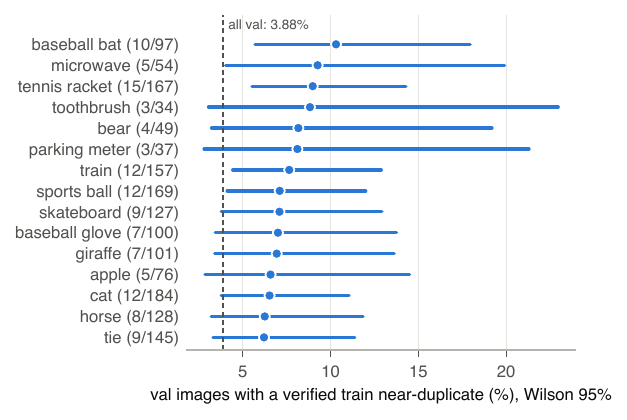}
  \caption{The 15 categories with the highest prevalence among those present in at least 30 val images (flagged / val images per category); Wilson 95\% intervals. Dashed line: all of val2017.}
  \label{fig:cats}
\end{figure}

\section{Image licences}
\label{app:licences}
Pair $k$ is the $k$-th panel of \cref{fig:examples}, left to right.
\begin{itemize}\setlength\itemsep{0pt}\footnotesize
\item Pair 1, val2017 image 137950: Attribution-NonCommercial (\url{http://creativecommons.org/licenses/by-nc/2.0/}); source \url{http://farm9.staticflickr.com/8316/8071805283_e6071463d7_z.jpg}
\item Pair 1, train2017 image 8548: Attribution-NonCommercial (\url{http://creativecommons.org/licenses/by-nc/2.0/}); source \url{http://farm9.staticflickr.com/8173/8071810513_b954552285_z.jpg}
\item Pair 2, val2017 image 235057: Attribution-NonCommercial-NoDerivs (\url{http://creativecommons.org/licenses/by-nc-nd/2.0/}); source \url{http://farm3.staticflickr.com/2881/9311642389_4459f55908_z.jpg}
\item Pair 2, train2017 image 409098: Attribution-NonCommercial-NoDerivs (\url{http://creativecommons.org/licenses/by-nc-nd/2.0/}); source \url{http://farm8.staticflickr.com/7447/9311643397_0ee64105e1_z.jpg}
\item Pair 3, val2017 image 39785: Attribution-NonCommercial (\url{http://creativecommons.org/licenses/by-nc/2.0/}); source \url{http://farm3.staticflickr.com/2135/1527508260_f040978547_z.jpg}
\item Pair 3, train2017 image 269786: Attribution-NonCommercial (\url{http://creativecommons.org/licenses/by-nc/2.0/}); source \url{http://farm3.staticflickr.com/2179/1527509620_1ac54d0d58_z.jpg}
\item Pair 4, val2017 image 210708: Attribution-NonCommercial-NoDerivs (\url{http://creativecommons.org/licenses/by-nc-nd/2.0/}); source \url{http://farm3.staticflickr.com/2402/2514703422_c8f1fc2c68_z.jpg}
\item Pair 4, train2017 image 185837: Attribution-NonCommercial-NoDerivs (\url{http://creativecommons.org/licenses/by-nc-nd/2.0/}); source \url{http://farm3.staticflickr.com/2404/2514703670_38b417aaf5_z.jpg}
\item Pair 5, val2017 image 156292: Attribution-NonCommercial-NoDerivs (\url{http://creativecommons.org/licenses/by-nc-nd/2.0/}); source \url{http://farm9.staticflickr.com/8032/7985089105_9dcf1a314e_z.jpg}
\item Pair 5, train2017 image 270222: Attribution-NonCommercial-NoDerivs (\url{http://creativecommons.org/licenses/by-nc-nd/2.0/}); source \url{http://farm9.staticflickr.com/8169/7985091339_60a4bb0082_z.jpg}
\item Pair 6, val2017 image 511398: Attribution-NonCommercial-ShareAlike (\url{http://creativecommons.org/licenses/by-nc-sa/2.0/}); source \url{http://farm7.staticflickr.com/6160/6158490165_2aa30e639d_z.jpg}
\item Pair 6, train2017 image 388352: Attribution-NonCommercial-ShareAlike (\url{http://creativecommons.org/licenses/by-nc-sa/2.0/}); source \url{http://farm8.staticflickr.com/7249/7555913650_b73c28506f_z.jpg}
\end{itemize}

\end{document}